\documentclass[journal]{IEEEtran}
\usepackage[T1]{fontenc}
\usepackage[utf8]{inputenc}
\usepackage{lmodern}
\usepackage{amsmath,amssymb}
\usepackage{booktabs}
\usepackage{array}
\newcolumntype{L}[1]{>{\raggedright\arraybackslash}p{#1}}
\usepackage{graphicx}

\usepackage{algorithm}
\usepackage{algpseudocode}
\usepackage{cite}
\usepackage[hidelinks]{hyperref}

\begin{document}

\title{Modeling choices can reverse dispatch rankings in hospital delivery robot simulations}

\author{Krzysztof Siwek and Aleksandra \'Swietlicka%
\thanks{Krzysztof Siwek (corresponding author) is with the Faculty of Electrical Engineering, Warsaw University of Technology, Koszykowa 75, 00-662 Warsaw, Poland (email: krzysztof.siwek@pw.edu.pl).}%
\thanks{Aleksandra \'Swietlicka is with the Institute of Automatic Control and Robotics, Faculty of Control, Robotics and Electrical Engineering, Pozna\'n University of Technology, Jana Paw{\l}a II 24, 61-138 Pozna\'n, Poland (email: aleksandra.swietlicka@put.poznan.pl).}}

\maketitle

\begin{abstract}
Can simplifying a hospital simulation change which dispatch rule appears to work best? We compared robot dispatch rules with human transport alone in 24,773 simulation runs based on 33,079 recorded requests and the route network of a hospital in Freiburg. In an exploratory experiment, omitting travel to the pickup point and ignoring location in dispatch decisions reversed the ranking of two rules. With pickup travel included, we tested three rules with two robots, four elevator cars, and fewer transporters on duty. When transporters loaded and unloaded the robots, the share of late or incomplete requests rose by 1.41 to 5.44 percentage points. When other staff could help immediately without coordination delays, that share fell by 0.39 to 0.79 points. With the same help but only three cars, two rules increased it by 0.45 and 0.38 points. A model that replaced the elevator queue with a fixed delay plus the average wait predicted reductions of 3.81 and 4.96 points for those same rules. Even with the average wait included, the simpler model missed the reversal.
\end{abstract}

\begin{IEEEkeywords}
discrete-event simulation, hospital logistics, delivery robots, model fidelity, sensitivity analysis, common random numbers
\end{IEEEkeywords}

\section{Introduction}
\label{sec:introduction}
\begin{figure}[ht]
\centering
\includegraphics[width=0.65\linewidth]{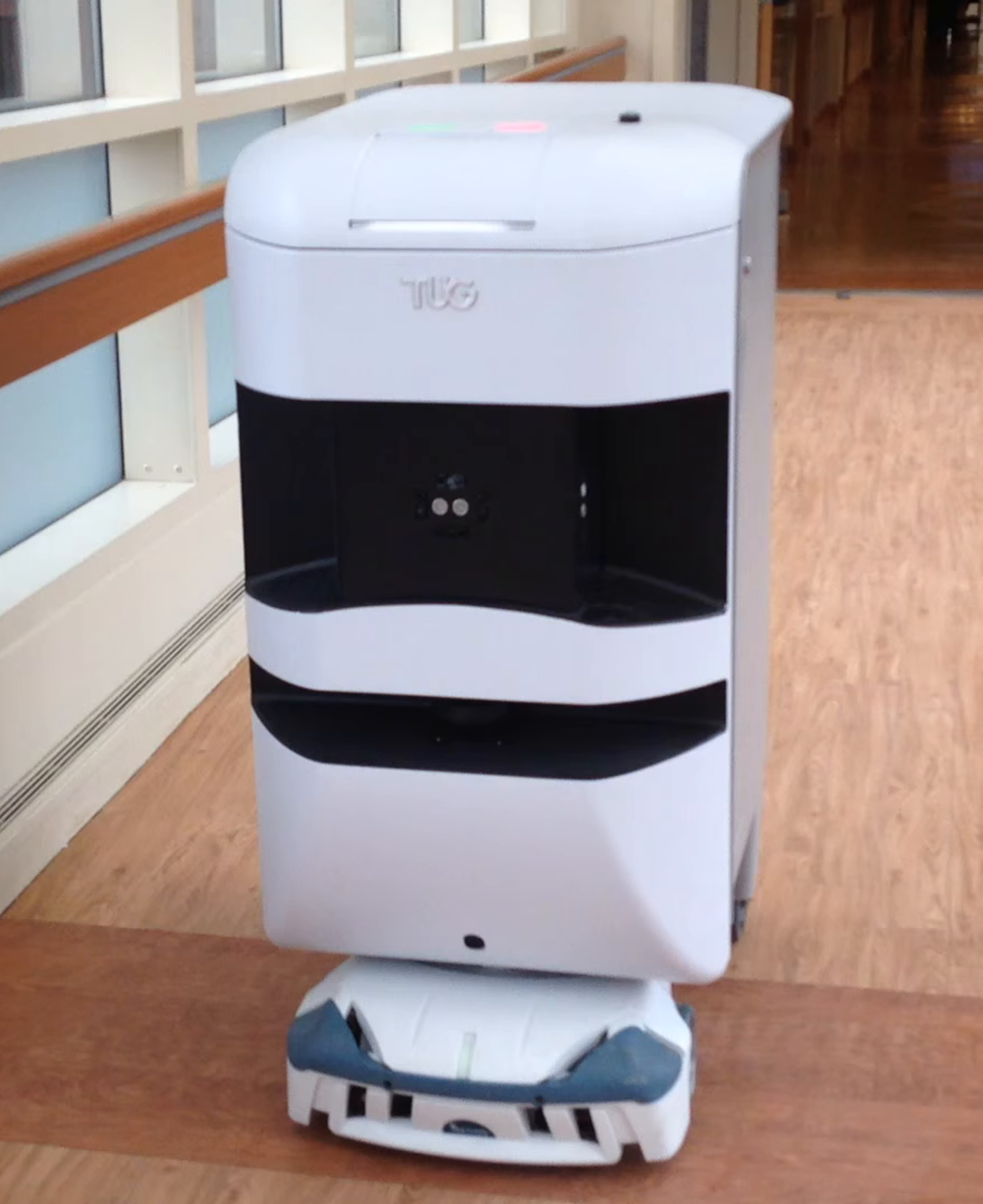}
\caption{TUG hospital delivery robot at the University of Pittsburgh Medical Center. The authors extracted and cropped this frame from a video by Z22, 2016~\cite{tugvideo2016}. The image remains under CC BY-SA 4.0. We used no data from this robot to calibrate or validate the model.}
\label{fig:tug}
\end{figure}

Every day, hospital staff carry specimens, medications, and equipment between wards, laboratories, and storage areas. In some hospitals, robots now carry part of this workload (Fig.~\ref{fig:tug}) \cite{marmaglio2023,cruz2024,babalola2024,kim2026}. A robot still needs someone to load it at the pickup point and someone to receive the item at the destination. Along the way, it may have to wait for an elevator that it shares with staff, patients, and visitors \cite{mutlu2008,ozkil2009,kirschling2009,lee2026}.

Hospitals can use simulation to compare transport options before deploying robots \cite{rossetti2000,fragapane2019,bhosekar2021,bhosekar2023,ge2025,lopez2022}. Most studies compare routing or dispatch rules within a given model of the hospital \cite{cheng2023,das2015,guzman2021,aziez2022}. Yet the level of detail a model needs depends on the decision it is meant to inform \cite{brooks1996,chwif2000,robinson2008,robinson2023,robinsonbrooks2025,chwif2006,vanderzee2019}. For example, would a hospital choose the same dispatch rule if the model replaced the elevator queue with an average wait?

We explore this question using transport requests and a route network from University Medical Center Freiburg \cite{hess2026}. We vary how the model represents travel to the pickup point, competition for elevators, and staff assistance at handoffs. Four questions guide the study.

\begin{description}
	
\item[RQ1] Which modeling choices change whether robots help or which dispatch rule performs best? Which change only the size of the effect?
	
\item[RQ2] When does demand overload the shared elevators, and does adding robots change that threshold?
	
\item[RQ3] How much does lateness fall when two extra transporters join each shift? What explains the difference between adding staff and adding two robots?
	
\item[RQ4] Which inputs and interactions explain most of the variation in lateness under human transport and in the effect of adding robots?
	
\end{description}
We designed a reproducible simulation study around these questions. An exploratory factorial experiment tests whether the comparisons hold when we change the model, elevator capacity, or outcome measure. We use additional staffing as a benchmark and examine how robots spend their time on each mission. Finally, we compare the combined influence of elevator capacity, cycle time, and demand with what a single load index can explain.

Our earlier study introduced the simulator and the adaptive resource-aware dispatch rule \cite{siwek2026arxiv}. Here we compare that rule with simpler alternatives. All rules use information available when a request arrives. A separate study examines rules that forecast staff availability \cite{siwek2026support}. The Freiburg records supply the requests and routes. We specify staffing, task classes, and deadlines for each scenario and simulate completion times.

\section{Related work}
\label{sec:related}
\subsection{Simulation and dispatching of hospital transport}
A robot can save a transporter a trip but still need that person's help at both ends. In an early simulation of hospital distribution, Rossetti et al. modeled couriers and robots sharing a bank of staff elevators and assumed that a nurse was always available to load the robots \cite{rossetti2000}. Later studies combined agent and discrete event models of guided vehicles \cite{fragapane2019}, linked inventory and vehicle control \cite{bhosekar2023}, optimized a fleet with dedicated elevators \cite{bhosekar2021}, and examined vehicle systems for operating rooms \cite{ge2025}.

Work in this journal has examined guided vehicles in a job shop \cite{kesen2007}, compared charging methods \cite{chen2021}, and studied vehicle control \cite{lopez2022}. A recent scheduling model links vehicle movements to elevator use in hospital logistics \cite{han2026}. Studies of dispatch consider both hospital robots \cite{das2015,cheng2023,guzman2021} and porters \cite{hanne2009,beaudry2010,kergosien2011}. For porters, travel to the pickup point is an important part of the task. For vehicles, that journey depends in part on where they wait between assignments \cite{leanh2006}.

Field observations illustrate why travel and elevator access matter. In one study of manual medication delivery, staff spent 67.7\% of transit time pushing the cart or waiting for elevators \cite{kirschling2009}. In another, a medication delivery robot failed more often as elevator use increased \cite{lee2026}.

Table~\ref{tab:literature} compares how published models represent these tasks. Most account for travel to the pickup point. Some reserve elevators for vehicles, some use a delay, and others omit elevators altogether. Where models account for other elevator users, they do so through a random or fitted delay \cite{rossetti2000,cheng2023}. Models that include handoffs generally assume staff are available or assign a fixed handling time. None of the earlier models in the table makes a robot wait for a member of a shared staff pool or tests how these assumptions affect the conclusions.

\begin{table*}[!t]
\centering
\scriptsize
\caption{How studies of hospital transport model pickup travel, elevators, and handoffs. DES denotes discrete event simulation and ABS denotes agent-based simulation.}
\label{tab:literature}
\setlength{\tabcolsep}{3pt}\begin{tabular}{L{0.14\linewidth}L{0.15\linewidth}L{0.17\linewidth}L{0.22\linewidth}L{0.21\linewidth}}
\toprule
Study & Vehicles, method & Pickup travel & Elevators and load profile & Staff at the handoffs \\
\midrule
Rossetti et al.\ \cite{rossetti2000} & Couriers and robots; DES & Fixed routes visiting the units & One bank as a resource; fitted delay for other users; hourly demand & Nurse always available \\
\addlinespace
Fragapane et al.\ \cite{fragapane2019} & Guided vehicles; ABS and DES & Nearest available vehicle travels to the sender & One vehicle per elevator at a time; hourly demand & Staff prepare goods before a vehicle is requested \\
\addlinespace
Bhosekar et al.\ \cite{bhosekar2021} & Guided vehicles; DES and optimization & Closest available vehicle travels to the pickup & Dedicated cart elevators with a queue; travel times by period of day & Carts docked before the request \\
\addlinespace
Ge et al.\ \cite{ge2025} & Guided vehicles; DES & From the docking location & Not described; constant arrival rate & Fixed restocking and handling times \\
\addlinespace
Cheng et al.\ \cite{cheng2023} & Mobile robots; stochastic routing & Routes start at the pharmacy depot & Random time per floor, no capacity; five periods of the day & Random service time, no staff resource \\
\addlinespace
Guzm\'an Ortiz et al.\ \cite{guzman2021} & Mobile robots; integer programming, genetic algorithm & Routes start and end at a depot & Edges that join floors, no capacity; static task set & Not modeled \\
\addlinespace
Aziez et al.\ \cite{aziez2022} & Guided vehicles; mixed-integer programming & Empty vehicle sent from the depot & Not modeled; time windows & Service time at each node \\
\addlinespace
This study & Trans\-porters and robots; DES & From the current position for both & Shared bank with a queue; load by hour of every day; recorded groups as a variant & Transporters from the shared pool; immediate help from other staff \\
\bottomrule
\end{tabular}
\end{table*}

\subsection{Verification, validation, and sensitivity}
When records are incomplete, researchers can still check a model against other models and test how it behaves under extreme conditions \cite{sargent2013}. Two sources of uncertainty matter here. Repeated runs at the same settings can yield different results, and uncertainty about the inputs can have an even larger effect \cite{barton2014}. Using common random numbers can reduce the variance of a difference between alternatives when their outputs are positively correlated \cite{law2015}.

Sensitivity analysis helps identify which inputs matter most, both individually and in combination \cite{sobol2001}. In this journal, researchers have used it to inform decisions in a hospital emergency service \cite{chetouane2012}. Paired matrices of inputs allow estimation of both first order and total sensitivity indices \cite{saltelli2010,jansen1999}. An existing sample can also provide estimates of first order indices \cite{plischke2013}. For arrivals that vary over time, a common approximation applies steady state equations to each interval separately \cite{green1991,whitt1993}. We follow the STRESS guidelines for reporting discrete event simulations \cite{monks2019}.

\section{Conceptual model}
\label{sec:model}
\subsection{Scope and structure}
\begin{figure*}[!t]
\centering
\includegraphics[width=\linewidth]{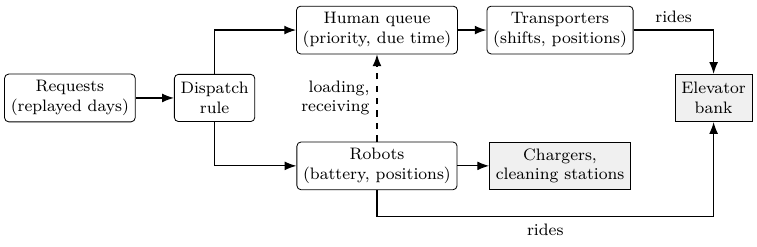}
\caption{Solid arrows show how requests move through the system and which resources they use. The dashed arrow shows how requests for help from robots enter the transporter queue.}
\label{fig:model}
\end{figure*}

The model represents a hospital delivery service that operates around the clock. Each request specifies one item, a pickup point, a destination, and a deadline. A dispatcher assigns the request to a transporter or a robot. The model tracks their locations, the transporters' shifts, and the robots' battery levels. It also represents the elevators, charging points, and cleaning facilities they use (Fig.~\ref{fig:model}). We exclude patient transport, interactions in corridors, robot route planning, carrying capacity, and the clinical consequences of delays.

For each simulated day, we draw one of the 92 recorded days at random with replacement. We then assign each request a task type at random, independently of time and location. The task type determines priority and processing times (Section~\ref{sec:inputs}). Priority 1 is the highest.

Transporters start each eight-hour shift at a common dispatch point. When the dispatcher uses location information, it assigns the request of highest priority to the available transporter who can reach the pickup point soonest. The transporter collects the item and delivers it along the hospital's route network. In the simplified model, we omit pickup travel and ignore the locations of both transporters and robots when assigning requests. A separate experiment compares two options after delivery. Transporters either wait at the destination or return to the dispatch point.

\subsection{Routes and the elevator bank}

The route network specifies travel distances, elevator rides, and the number of floors traveled. It identifies 61 elevator cars in 34 groups. We had no records of elevator use by patients, staff, or visitors, so we represented the capacity available for deliveries as a single bank of four effective cars.

Transporters and robots join the same queue when they reach an elevator. They take the next available car in order of arrival and occupy it for the duration of the ride. The reference runs in Table~\ref{tab:factorial} omit passenger arrivals. In separate experiments, we vary passenger traffic or use the 34 recorded groups with assumed levels of background use. The simplified model retains the ride time but removes the queue and the capacity constraint.

\subsection{Robot missions and staffed handoffs}

When the dispatcher uses location information, it assigns each request accepted for robot delivery to the idle robot closest to the pickup point. In the reference scenario, the robot travels there and waits for a transporter to load it. At the destination, it waits again for a transporter to receive the item. Both requests for help enter the same queue as deliveries and inherit the original priority and deadline. Loading includes coordination and any recovery from failures. Transporters also help clean robots after missions that require it.

Energy use is proportional to the planned mission duration. Robots charge when they need more energy for a mission or when the battery falls below the specified threshold. Once a request enters the human queue, it stays there until a transporter takes it or the run ends.

In the alternative scenario, staff in laboratories or patient care areas are immediately available to load, receive, and help with cleaning. These tasks bypass the transporter queue. We retain loading, receiving, and recovery times but omit the separate coordination delay. The two scenarios therefore differ in who helps, how long robots wait for help, and whether coordination takes additional time.

Our primary outcome, \emph{lateness}, is the share of requests from the measurement period that miss their deadline or remain open at the end of the run. We also report lateness among urgent requests. For completed requests, we report the mean time from request to completion alongside the share of requests left unfinished. Other outcomes include elevator waits, facility utilization, and \emph{coverage}, the share of requests that robots complete.

\section{Input data and assumptions}
\label{sec:inputs}
The Freiburg dataset contains 33,079 transport requests over 92 days \cite{hess2026}. Daily demand ranged from 140 to 521 requests and averaged 359.6. The route network has 6,707 nodes and 13,834 edges, including elevator connections. Across the 1,913 distinct pairs of origins and destinations, the median travel distance was 298~m. Elevators were part of 88.2\% of trips.

The records do not specify completion times, shift schedules, item types, priorities, or deadlines. We simulate completion times and set the other values for each scenario (Table~\ref{tab:inputs}). The main analysis uses a balanced task mix. To explore a setting in which specimens dominate, we also use a mix with 84\% specimens, based on event counts in the MIMIC-IV demonstration databases \cite{mimicdemo,mimiced,johnson2023}. Neither mix describes observed transport activity in Freiburg.

\begin{table*}[!t]
\centering\scriptsize
\caption{Model inputs. O: observed in the dataset; A: assumed; C: calibrated in this study.}
\label{tab:inputs}
\begin{tabular}{p{0.33\linewidth}p{0.25\linewidth}p{0.30\linewidth}}
\toprule
Input & Reference value & Source and range examined \\
\midrule
Requests, routes, network & 92 recorded days & O; demand scaled 0.75 to 1.25 \\
Task mix (specimen, medication, supply, instrument) & 40, 30, 20, 10\% & A; second mix 84, 15, 1, 0.05\% \\
Deadlines for these classes & 25, 35, 120, 45 min & A; specimen 60 min \\
Loading and receiving times & 1.0+0.8, 1.4+1.0, 2.0+1.5, 2.5+1.5 min & A; scaled 0.75 to 1.25 \\
Walking and robot speed & 72 and 54 m/min & A; 55 to 90 and 35 to 75 \\
Congestion factor & lognormal, $\sigma=0.18$, floor 0.65 & A; $\sigma$ 0.10 to 0.35 \\
Elevator cycle and time per floor & 2.2 and 0.25 min & A; cycle 1.2 to 4.0 \\
Elevator cars & 4, pooled (effective) & A; 2 to 8; 34 recorded groups with 61 cars (O) \\
Reference roster (night, day, evening) & 8, 30, 24 & A; 496 staffed h per day \\
Lean roster & 4, 14, 11 & C; 232 staffed h per day \\
Fleet & 2 robots & A; 1 to 6 \\
Battery, energy use, charging threshold & 4 kWh, 0.025 kWh/min, 25\% & A; 2 kWh \\
Chargers & $2\times2$ kW & A; 1 charger, 1 kW \\
Coordination at loading & lognormal, scale 2 min & A; 1 to 4 min \\
Failure probability, recovery & 0.02, exponential, mean 12 min & A; 0.005 to 0.05 \\
Cleaning & 2 min staff, 7 min station, 2 stations & A; 3 to 12 min, 1 station \\
\bottomrule
\end{tabular}
\end{table*}

We use two staffing schedules throughout the study. With human transport alone, the reference roster provides 496 staff hours per day at 18\% utilization. The lean roster provides 232 hours at 43\% utilization. It was the smallest roster we tested that met all three screening criteria. Overall lateness could not exceed 10\%, urgent lateness could not exceed 14.6\%, and fewer than 0.5 requests per run could remain incomplete on average. At the next smaller roster, overall lateness rose to 13.6\%.

We revised the criteria before comparing dispatch rules because no roster met the initial limits. For urgent requests, we set the limit at twice the 7.3\% lateness rate observed with the reference roster during screening. We report results for both rosters separately and examine the full range of staffing levels in Section~\ref{sec:robustness}.

\section{Dispatch rules}
\label{sec:rules}
We compare six dispatch rules. Each rule makes a single decision when a request arrives, using the current state of the system. Under \emph{Human transport} (H), every request enters the transporter queue and no robots are available. The five robot rules start with a deterministic estimate of the time needed to complete request $i$ at time $t$,
\begin{equation}
\begin{split}
\widehat T_i(t)={}&T_i^{\mathrm{pick}}(t)+t_i^{L}+\frac{D_i}{v_R}\\
&+t_E n_i^{E}+t_F n_i^{F}+t_i^{R},
\end{split}
\label{eq:deterministic}
\end{equation}
where $T_i^{\mathrm{pick}}$ is deterministic travel of the nearest idle robot to the pickup point, $t_i^{L}$ and $t_i^{R}$ are loading and receiving times, $D_i$ is route distance, $v_R$ is robot speed, and $n_i^{E}$ and $n_i^{F}$ are elevator rides and floors with times $t_E$ and $t_F$. RI, CD, DA, and ARAD inflate this estimate using current elevator load,
\begin{equation}
\widetilde T_i(t)=\widehat T_i(t)\bigl(1+\alpha P_E(t)\bigr),
\label{eq:prediction}
\end{equation}
where $P_E(t)$ is the number of occupied cars plus queued rides divided by the number of cars, and $\alpha=0.15$. With a fixed elevator delay, there is no queue or occupancy pressure, so $P_E(t)=0$. Let $\delta_i$ be the due time, $I(t)$ the number of idle transporters, $W(t)$ the number of transporters on shift, $Q(t)$ the length of the human queue, $R(t)$ the number of idle robots, and $N$ the fleet size. Every robot rule requires $R(t)\ge1$.

\emph{Robot if idle} (RI) admits a request if
\begin{equation}
\widetilde T_i(t)\le\delta_i-t .
\label{eq:ri}
\end{equation}

\emph{Class dedicated} (CD) applies condition~\eqref{eq:ri} only to supply and medication requests, as in deployments that reserve robots for routine classes.

\emph{Deadline admission} (DA) adds $I(t)=0$ to condition~\eqref{eq:ri}, so that robots act as overflow capacity.

\emph{Adaptive resource-aware dispatch} (ARAD) uses the controller from the earlier study \cite{siwek2026arxiv}. As in DA, every request must meet the deadline check in Eq.~\eqref{eq:ri} and find no idle transporter, $I(t)=0$. For requests of lower priority, ARAD also applies three gates,
\begin{equation}
\begin{gathered}
\frac{Q(t)}{\max(1,W(t))}\ge\theta_H,\\
\max\bigl(P_C(t),P_S(t)\bigr)\le\theta_S,\\
R(t)>\min(r,\,N-1),
\end{gathered}
\label{eq:arad}
\end{equation}
where $P_C$ and $P_S$ equal the number of occupied resources plus waiting requests divided by capacity, for chargers and cleaning stations respectively. The settings are $\theta_H=0.25$, $\theta_S=1$, and $r=1$. With two robots, the reserve gate requires both to be idle before a request of lower priority can be admitted.

\emph{Proximity} (PX) compares the robot with the nearest idle transporter. It admits a request if $\widehat T_i(t)\le\delta_i-t$ and
\begin{equation}
\widehat T_i(t)+S_i\Bigl(1+\frac{Q(t)}{\max(1,W(t))}\Bigr)<T_i^{H}(t),
\label{eq:px}
\end{equation}
where $S_i=t_i^{L}+t_i^{R}+\bar c$ is the staff time of the two handoffs with mean coordination time $\bar c=2$~min. The human estimate is $T_i^{H}=\min_k \tau_H(x_k,o_i)+\widehat T_i^{H}$ when transporters are idle, with $\tau_H(x_k,o_i)$ the travel time of idle transporter $k$ to the origin and $\widehat T_i^{H}$ the human counterpart of Eq.~\eqref{eq:deterministic} without pickup travel. When no transporter is idle, $T_i^{H}=\widehat T_i^{H}\bigl(1.5+(Q(t)+1)/\max(1,W(t))\bigr)$. PX charges handling twice, in $\widehat T_i$ and in $S_i$, and is deliberately cautious.

The values of $\alpha$ and the thresholds are carried over from the preprint \cite{siwek2026arxiv}. Section~\ref{sec:robustness} varies $\alpha$. The admission estimates omit the wait for transporters at handoffs. Section~\ref{sec:decomposition} quantifies that wait.

\section{Implementation and verification}
\label{sec:verification}
\subsection{Implementation}
\label{sec:implementation}
We implemented the model in Python 3.12 using SimPy 4.1.2. Separate processes generate requests, track transporters and robots, and simulate passenger arrivals and other elevator use. Elevators, charging points, and cleaning stations are shared resources. Only the experiments on robot priority change the order of access to elevators.

Transporters take requests in order of priority. The dispatcher breaks ties by deadline and then by arrival order. It selects the nearest idle robot from a SimPy filter store. We use NetworkX to compute and store the shortest paths through the hospital. Dispatch decisions use deterministic travel times. During a trip, however, the model draws a random congestion factor, and the traveler requests a car on reaching an elevator. Algorithm~\ref{alg:dispatch} shows the dispatch logic for the reference model.

\begin{algorithm*}[!t]
\caption{Dispatch of request $i$ arriving at time $t$.}
\label{alg:dispatch}
\begin{algorithmic}[1]
\State look up the route from $o_i$ to $d_i$; set class, priority, and due time $\delta_i$
\If{rule is H \textbf{or} $R(t)=0$}
  \State put $i$ in the human queue with key (priority, $\delta_i$, arrival order)
\Else
  \State $k\gets$ idle robot nearest to $o_i$; compute $\widehat T_i(t)$ and $\widetilde T_i(t)$ (Eqs.~\ref{eq:deterministic}--\ref{eq:prediction})
  \If{the admission condition of the rule holds (Eqs.~\ref{eq:ri}--\ref{eq:px})}
    \State remove $k$ from the idle robots and start the mission process of $i$ with $k$
  \Else
    \State put $i$ in the human queue
  \EndIf
\EndIf
\Statex \textbf{Mission process:} travel to $o_i$; put a loading request in the human queue and wait for a transporter; travel to $d_i$, holding an elevator car on each ride; put a receiving request in the human queue and wait; clean if required; charge if the battery is at or below the threshold; return $k$ to the idle robots.
\Statex \textbf{Transporter process:} while on shift, take the next request assigned to it; travel to its origin; serve it (transport or support task); remain idle at its destination.
\end{algorithmic}
\end{algorithm*}

Each run uses three Mersenne Twister streams initialized from the same run seed \cite{matsumoto1998}. One stream selects days and task classes, another governs travel, handling, coordination, and failures, and the third generates passenger traffic. Within a scenario, all rules replay the same days and task classes. The service stream stays synchronized across rules only as long as they draw random numbers in the same order. Repeating a run with the same configuration and seed reproduces its results.

A driver script reads the experimental design from configuration files and runs the simulations in parallel. It writes one record per run and stores the hashes of the design, inputs, and code in a manifest. Simulating 38 days takes 10 to 45 seconds on one core. The 24,773 runs took about 110 core-hours.

\subsection{Verification and validation}
\label{sec:vv}
We combined 52 automated tests with the verification and validation techniques in Table~\ref{tab:sargent}, following Sargent \cite{sargent2013}. Without observations of hospital operations or access to staff, we could not assess historical data validity, predictive validity, or event validity, or conduct Turing tests.

\begin{table*}[!t]
\centering\scriptsize
\caption{Verification and validation techniques after Sargent \cite{sargent2013} applied in this study.}
\label{tab:sargent}
\setlength{\tabcolsep}{3pt}\begin{tabular}{p{0.17\linewidth}p{0.43\linewidth}p{0.34\linewidth}}
\toprule
Technique & Application & Result \\
\midrule
Comparison to other models & Preprint rules with original options, present and earlier simulator & Identical outcomes \\
 & Elevator wait against the Allen--Cunneen approximation & Same order of magnitude in stable hours \\
 & Operating figures against published values (Table~\ref{tab:plausibility}) & Same order as the reported values \\
Degenerate tests & Empty fleet; one robot with one or two chargers; no pickup travel & Equal to human transport; no charger effect; lateness near zero \\
Extreme condition tests & Two cars with a 4-min cycle; 24 passenger trips per hour; roster scaled to 0.30 & Saturation with up to 99\% late; backlog reported, not lost \\
Internal validity & 30 seeds per cell; two replications per Latin hypercube point & Coefficient of variation of human lateness 0.18 and 0.13; rank correlation 0.87 between replications of the penalty \\
Traces & Log of 94,318 robot missions; hourly elevator log & Components sum to mission time; outcomes unchanged by logging \\
Data validity & Network routes against the 1,913 recorded pairs & Equal distance, rides, and floors \\
Sensitivity analysis & Factorial experiment, Latin hypercube, Sobol design, sweeps & Section~\ref{sec:results} \\
Repro\-ducibility & Reruns on other machines and after code changes & Identical in all output fields \\
\bottomrule
\end{tabular}
\end{table*}

We identified two faults in the earlier code. A request could be lost if it arrived at the instant a shift ended, and the priority queue could return requests in the wrong order. The corrected model retains and counts requests that are still open at the end of the run. Across 720 reruns of the earlier experiment, the corrections changed the late or incomplete share by at most 0.3 percentage points.

We checked how closely the Allen--Cunneen approximation reproduced the mean elevator wait in each simulation run \cite{whitt1993}. For each run, we divided the estimated mean wait by the simulated mean. When we estimated a separate arrival rate for each hour of each day, the median ratio was 57\% among runs with no overloaded hours. When we included all runs but used only stable hours within each run, it was 64\%. Using a daily rate or averaging hourly rates across days with Poisson arrivals gave median ratios of only 2\% to 19\% \cite{green1991}. The size of this underestimate is consistent with the convex relationship between wait and load and the nearly fourfold variation in daily demand.

Table~\ref{tab:plausibility} compares model outputs with published values from other settings as plausibility checks. The simulated time from request to completion is below the published range at the reference roster and within it at the lean roster. The published porter study concerns patient transport and uses a different starting point for its timing. These comparisons do not provide operational validation at Freiburg.

\begin{table*}[!t]
\centering\scriptsize
\caption{Operating figures of the model under human transport (reference and lean roster) and published values.}
\label{tab:plausibility}
\begin{tabular}{p{0.22\linewidth}p{0.14\linewidth}p{0.52\linewidth}}
\toprule
Quantity & Model & Published value \\
\midrule
Elevator wait per trip & 0.92 and 0.53 min & Design interval below 40 s in the peak period, with waits of 65\% to 80\% of the interval \cite{va2018} \\
Travel to pickup & 4.4 and 6.4 min & Average wait for a porter of 5 min \cite{kataria2024} \\
Request to completion & 15.2 and 20.6 min & 18 to 28 min from assignment to completion in patient portering \cite{kataria2024} \\
Share of task time in travel and elevators & about 85\% & 67.7\% of manual transit time \cite{kirschling2009} \\
Sensitivity of robots to elevator load & Section~\ref{sec:elevator} & Failure odds ratio 1.33 per ten points of elevator operating rate \cite{lee2026} \\
\bottomrule
\end{tabular}
\end{table*}

\section{Experimental design}
\label{sec:design}
Each run begins with seven days of warm-up. We measure outcomes for the next 30 days and allow one more day to clear outstanding requests. We compared warm-up periods of 0, 7, and 14 days and measurement periods of 30 and 60 days. The differences were within the reported half-width of the 95\% interval, 0.25 percentage points.

We finalized the main design after studying run length and staffing, before comparing dispatch rules (Table~\ref{tab:blocks}). Eight planned contrasts compare RI, CD, ARAD, and PX with human transport under each roster. All eight use the balanced task mix and a specimen deadline of 25 minutes. We adjust their $p$ values using Holm's method \cite{holm1979}. We also report DA as a descriptive comparison to show what happens when we remove the extra conditions that ARAD imposes on requests of lower priority.

We use the same random seed across rules within a scenario and across matrices within each row of the variance analysis. We calculate 95\% Student $t$ intervals from the paired differences across seeds. In the main experiment, pairing reduced the variance of these differences by a median factor of 14.8 across 40 contrasts. The factors ranged from 2.1 to 59.8. The elevator grid uses a different set of seeds, which explains the small differences between its baseline values and those of the main comparison.

The global sensitivity analysis includes a Latin hypercube design with 256 points over nine inputs and two replications per point \cite{mckay1979}. We treat the twelve blocks added after the main results became available as exploratory. Where comparisons require pairing, these blocks reuse the original seeds. Their intervals describe sampling uncertainty in the simulations under the chosen inputs. The Holm adjustment applies only to the eight planned contrasts.

\begin{table*}[!t]
\centering\scriptsize
\caption{Experimental blocks; runs include human transport. Post hoc blocks were added after the main results.}
\label{tab:blocks}
\begin{tabular}{p{0.24\linewidth}p{0.50\linewidth}rr}
\toprule
Block & Factors & Seeds & Runs \\
\midrule
Run length & warm-up 0, 7, 14 days; 30, 60 measured days; H, RI & 15 & 180 \\
Roster calibration & 15 scaled rosters, then 3 candidates; H & 5, 30 & 165 \\
Main comparison & 2 rosters, 2 mixes, 2 specimen deadlines, 6 rules & 30 & 1,440 \\
Elevator bank & 2, 3, 4, 6, 8 cars; cycle 1.2, 2.2, 4.0 min at reference roster and 2.2 min at lean roster; H, ARAD, RI & 20 & 1,200 \\
Passenger traffic & 0, 6, 12, 24 trips per hour; 2, 4 cars; H, RI & 20 & 320 \\
Pickup travel & with and without; 2, 4 cars; H, RI & 20 & 160 \\
Fleet and charging & 1, 2, 4, 6 robots; battery, chargers, power; RI & 20 & 700 \\
Cleaning & 3, 7, 12 min; 1, 2 stations; 2, 4 robots; RI & 20 & 240 \\
Layout & 5 virtual layouts; H, ARAD, RI & 20 & 400 \\
Global sensitivity & 9 inputs, 256 points; H, RI & 2 & 1,024 \\
Mission log & repeat of main cells; ARAD, RI, PX & 30 & 180 \\
\midrule
Extra transporters (post hoc) & 1, 2, 4 extra transporters per shift; 2 rosters; H & 30 & 180 \\
Idle positioning (post hoc) & wait at drop-off or return to base; 3 cells; H, RI & 20 & 240 \\
Elevator bank, hourly log (post hoc) & as elevator bank & 20 & 1,200 \\
Handoffs outside the pool (post hoc) & handoffs and cleaning by staff outside the transporter pool; 2 rosters; 6 rules & 30 & 360 \\
Elevator groups (post hoc) & 34 recorded groups; background use 0 to 80\% of car time; 2 rosters; H, ARAD, RI & 20 & 840 \\
Robot use of elevators (post hoc) & 0, 0.5, 1.0 min per ride; robots first or last; 3 cells; H, RI & 20 & 360 \\
Roster sweep (post hoc) & 15 rosters scaled 0.30 to 1.00; H, ARAD, RI & 20 & 900 \\
Elevator allowance (post hoc) & $\alpha$ 0, 0.15, 0.30, 0.60; 2 rosters; ARAD, RI & 30 & 480 \\
Modeling choices (post hoc) & pickup travel, elevator queue or delay, handoff arrangement; 2 rosters; H, ARAD, PX, RI & 30 & 1,680 \\
Modeling choices, 3 cars (post hoc) & cells with pickup travel and a queue repeated with 3 cars; 2 rosters; H, ARAD, PX, RI & 30 & 420 \\
Fixed delay with mean wait (post hoc) & cells with pickup travel and a fixed delay plus the mean wait with 3 or 4 cars; 2 rosters; H, ARAD, PX, RI & 30 & 840 \\
Variance-based sensitivity (post hoc) & 9 inputs, 512 Sobol rows with one seed each, 11 matrices; H, RI & 512 & 11,264 \\
\bottomrule
\end{tabular}
\end{table*}

\subsection{Modeling choices}
\label{sec:design-factorial}
We varied three features of the model in an exploratory factorial experiment. In one version, the dispatcher used current locations and the model included travel to the pickup point. In the other, we removed both features. For elevators, we compared a shared queue with a fixed delay per ride. For handoffs, we compared transporters with other staff who could help immediately. The latter arrangement also removed coordination time and changed who helped with cleaning.

We ran ARAD, PX, and RI for every combination under both rosters. Human transport required only one run per seed for each combination of the other factors because it involves no robot handoffs. With 30 paired seeds, the design comprised 1,680 runs. For each seed, we measured how much lateness changed when we added robots to the same scenario. We then compared these changes across scenarios. To assess the ranking of the rules, we also compared RI and ARAD directly with PX.

We repeated the scenarios with pickup travel and an elevator queue using three cars and the same seeds (420 runs). The fixed delay alone is independent of capacity, so the results for that model apply to either number of cars.

In another 840 runs, we added the mean wait from the corresponding queue model under human transport. We added it once per trip involving an elevator. With four cars, the mean waits were 0.93 minutes under the reference roster and 0.54 minutes under the lean roster. With three cars, they rose to 6.39 and 2.50 minutes, respectively. The dispatcher did not include this extra wait in its estimates.

\subsection{Variance-based sensitivity}
\label{sec:design-sobol}
The variance-based design uses the nine inputs and ranges of the Latin hypercube (Table~\ref{tab:inputs}). A scrambled Sobol sequence of 512 points in 18 dimensions gives matrices $A$ and $B$, and for every input $j$ a matrix $A_B^{(j)}$ equals $A$ with column $j$ taken from $B$ \cite{saltelli2010}. The $11\times512$ points, run under human transport and RI, give 11,264 runs; the number of cars is mapped to the integers 2 to 8. As in the Latin hypercube, all points use the reference roster, the balanced mix, and handoffs by transporters. With $f$ an outcome and $V$ its variance, the first-order and total indices of input $j$ were estimated as
\begin{equation}
S_j=\frac{\widehat{\mathrm{Var}}\bigl(\mathrm{E}[f\mid x_j]\bigr)}{V},\qquad
S_{Tj}=\frac{\overline{\bigl(f(A)-f(A_B^{(j)})\bigr)^2}}{2V}.
\label{eq:sobol}
\end{equation}
The overline denotes an average across rows \cite{jansen1999}. The outcome $f$ is measured for one simulation seed per design row. For RI, it is the paired difference from human transport at the same input settings and seed. The variance therefore includes variation across input settings and simulation replications \cite{hart2017}. The conditional means use 16 equally sized groups for continuous inputs and separate levels for integer inputs over all 5,632 evaluations \cite{plischke2013}. We estimate the joint share for car count, cycle time, and demand from their $7\times5\times4$ groups. We use 64 groups of design rows for a jackknife interval. The paired matrix estimator for the first-order indices \cite{saltelli2010} was imprecise at this sample size. The sum across all nine first-order indices for RI was 0.32 (bootstrap 95\% interval from $-0.50$ to 1.15).

To test how much of this variation a simpler measure could capture, we combined demand, cycle time, and elevator capacity in a single index,
\begin{equation}
	\Lambda=\frac{m\,t_E}{c},
	\label{eq:load}
\end{equation}
where $m$ is the demand multiplier, $t_E$ is the elevator cycle time in minutes, and $c$ is the number of effective cars. The index approximates offered load within this design and equals 0.55 at the reference settings. It does not explicitly account for hourly ride rates, travel time per floor, or passenger arrivals.

\section{Results}
\label{sec:results}
\subsection{How dispatch rules and staffing affect lateness}
\label{sec:main}
\begin{figure*}[!t]
\centering
\includegraphics[width=0.8\linewidth]{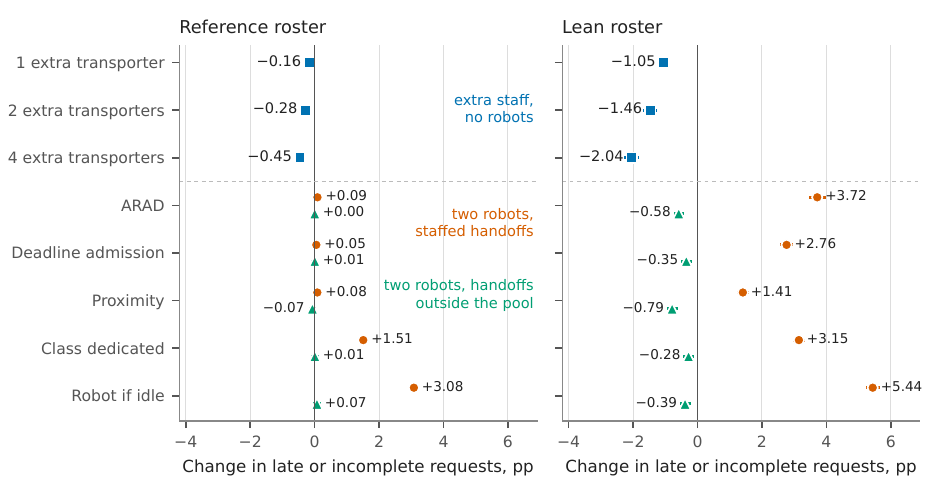}
\caption{Change in the share of late or incomplete requests relative to human transport alone. Squares show the effect of adding transporters. Circles and triangles show the effect of adding two robots when transporters or other staff handle the handoffs, respectively. Bars show 95\% intervals across 30 paired seeds.}
\label{fig:effects}
\end{figure*}

When transporters loaded and unloaded the robots, estimated lateness rose under all five rules (Table~\ref{tab:main} and Fig.~\ref{fig:effects}). With human transport alone, 3.04\% of requests were late or incomplete under the reference roster and 7.07\% under the lean roster.

Under the reference roster, robots handled at most 0.3\% of requests under ARAD, DA, and PX. In each case, lateness changed by less than 0.1 percentage points. The interval for DA included zero. Robots handled more requests under CD (11.6\%) and RI (12.9\%), and lateness rose by 1.51 and 3.08 points, respectively.

Under the lean roster, lateness rose by 1.41 to 5.44 points across the five rules. ARAD raised lateness more than CD even though it assigned fewer requests to robots. ARAD sends a robot only when all transporters are busy, so the robot may have to wait for the very staff it is meant to relieve. All eight planned contrasts differed from zero after adjustment.

\begin{table*}[!t]
\centering\scriptsize
\caption{Late or incomplete requests, balanced mix, 25-minute specimen deadline, 30 paired seeds. Differences against human transport at the same roster; Holm-adjusted $p$ values for the eight planned contrasts.}
\label{tab:main}
\setlength{\tabcolsep}{2.5pt}\begin{tabular}{lrrrcr}
\toprule
Arm & Coverage, \% & Late, \% & Difference, pp & 95\% interval & $p$ (Holm) \\
\midrule
\multicolumn{6}{l}{\textit{Reference roster} (utilization 18\%)}\\
Human transport only & -- & 3.04 & -- & -- & --\\
1 extra transporter & -- & 2.88 & $-$0.16 & $-$0.23 to $-$0.10 & --\\
2 extra transporters & -- & 2.76 & $-$0.28 & $-$0.36 to $-$0.21 & --\\
4 extra transporters & -- & 2.59 & $-$0.45 & $-$0.54 to $-$0.36 & --\\
ARAD & 0.1 & 3.13 & +0.09 & +0.03 to +0.14 & 0.007\\
Deadline admission & 0.1 & 3.10 & +0.05 & $-$0.01 to +0.11 & --\\
Proximity & 0.3 & 3.13 & +0.08 & +0.02 to +0.14 & 0.007\\
Class dedicated & 11.6 & 4.55 & +1.51 & +1.43 to +1.59 & $<$0.001\\
Robot if idle & 12.9 & 6.12 & +3.08 & +2.99 to +3.17 & $<$0.001\\
\addlinespace
\multicolumn{6}{l}{\textit{Lean roster} (utilization 43\%)}\\
Human transport only & -- & 7.07 & -- & -- & --\\
1 extra transporter & -- & 6.01 & $-$1.05 & $-$1.19 to $-$0.91 & --\\
2 extra transporters & -- & 5.60 & $-$1.46 & $-$1.63 to $-$1.30 & --\\
4 extra transporters & -- & 5.02 & $-$2.04 & $-$2.23 to $-$1.85 & --\\
ARAD & 2.3 & 10.78 & +3.72 & +3.49 to +3.94 & $<$0.001\\
Deadline admission & 2.6 & 9.83 & +2.76 & +2.60 to +2.93 & --\\
Proximity & 1.7 & 8.47 & +1.41 & +1.28 to +1.54 & $<$0.001\\
Class dedicated & 10.4 & 10.21 & +3.15 & +3.01 to +3.28 & $<$0.001\\
Robot if idle & 11.7 & 12.50 & +5.44 & +5.26 to +5.61 & $<$0.001\\
\bottomrule
\end{tabular}
\end{table*}

Under the lean roster, 11.9\% of urgent requests were late or incomplete with human transport alone. That share rose to between 18\% and 19\% under ARAD and RI. When specimens made up a larger share of requests, the increase in overall lateness under RI reached 5.6 points with the reference roster and 9.6 points with the lean roster. RI still produced the largest increase with this task mix.

Extending the specimen deadline to 60 minutes narrowed the differences and changed the ranking. CD, which assigns no specimens to robots, then produced the largest increase in lateness under both rosters and with both task mixes. Lateness under CD exceeded that under RI by 0.36 to 1.04 points. All four 95\% intervals excluded zero.

Larger fleets increased both coverage and lateness under RI. Lateness rose by 0.21 points per unit of coverage ($r=0.995$). Changing the cleaning time or the number of cleaning stations affected lateness by at most 0.3 points. Halving the charging power reduced coverage and, with it, lateness. The reduction in lateness was 0.6 points in the reference setting with two robots and up to 2.4 points with six.

For comparison, adding two transporters per shift provided 48 extra staff hours per day. Lateness fell by 0.28 points under the reference roster and 1.46 points under the lean roster. These transporters took requests from the same queue as their colleagues and completed deliveries without robot handoffs. Under the lean roster, lateness with robots and transporter handoffs exceeded this staffing benchmark by 2.9 to 6.9 points across the five rules.

\subsection{Three modeling choices}
\label{sec:factorial}
Table~\ref{tab:factorial} shows how the results for RI, PX, and ARAD depend on the three modeling choices. We report each rule's effect as the change in lateness relative to human transport in the same scenario. Positive values mean more late or incomplete requests. The first row repeats the main comparison from Table~\ref{tab:main}.

\begin{table*}[!t]
\centering\footnotesize
\caption{How modeling choices affect lateness for the balanced mix with a specimen deadline of 25 minutes and 30 paired seeds. H gives the percentage of late or incomplete requests under human transport. RI, PX, and ARAD show changes from H in percentage points. A circle marks a 95\% interval that includes zero. The first eight rows assume four cars. The delay applies per ride, and the added mean wait applies once per trip involving an elevator. Staff either belong to the transporter pool or work outside it.}
\label{tab:factorial}
\setlength{\tabcolsep}{2.5pt}\begin{tabular}{lllrrrrrrrr}
\toprule
 & & & \multicolumn{4}{c}{Reference roster} & \multicolumn{4}{c}{Lean roster} \\
\cmidrule(lr){4-7}\cmidrule(lr){8-11}
Pickup & Elev. & Handoffs & H & RI & PX & ARAD & H & RI & PX & ARAD \\
\midrule
yes & queue & pool & 3.04 & +3.08 & +0.08 & +0.09 & 7.07 & +5.44 & +1.41 & +3.72\\
yes & queue & outside & 3.04 & +0.07 & $-$0.07 & 0.00$^\circ$ & 7.07 & $-$0.39 & $-$0.79 & $-$0.58\\
yes & delay & pool & 1.21 & +2.85 & +0.08 & 0.00$^\circ$ & 4.09 & +4.05 & +0.64 & +1.79\\
yes & delay & outside & 1.21 & +0.21 & +0.01$^\circ$ & $-$0.01$^\circ$ & 4.09 & $-$0.45 & $-$0.58 & $-$0.63\\
no & queue & pool & 0.01 & +0.14 & +0.22 & 0.00$^\circ$ & 0.01 & +0.14 & +0.20 & +0.02\\
no & queue & outside & 0.01 & +0.10 & +0.13 & 0.00$^\circ$ & 0.01 & +0.09 & +0.11 & +0.01\\
no & delay & pool & 0.00 & +0.15 & +0.20 & 0.00$^\circ$ & 0.00 & +0.15 & +0.19 & +0.03\\
no & delay & outside & 0.00 & +0.09 & +0.12 & 0.00$^\circ$ & 0.00 & +0.10 & +0.11 & +0.01\\
\addlinespace
\multicolumn{11}{l}{\emph{Three elevator cars (post hoc)}}\\
yes & queue & pool & 21.14 & +6.18 & +0.58 & +0.65 & 34.77 & +8.28 & +4.82 & +7.97\\
yes & queue & outside & 21.14 & $-$1.08 & $-$0.64 & $-$0.02$^\circ$ & 34.77 & +0.45 & $-$0.47 & +0.38\\
\addlinespace
\multicolumn{11}{l}{\emph{Fixed delay plus mean wait, four cars (post hoc)}}\\
yes & delay+wait & pool & 1.90 & +3.63 & +0.07 & +0.06 & 5.79 & +4.57 & +0.77 & +2.24\\
yes & delay+wait & outside & 1.90 & +0.43 & $-$0.03$^\circ$ & +0.01$^\circ$ & 5.79 & $-$0.69 & $-$0.89 & $-$1.01\\
\addlinespace
\multicolumn{11}{l}{\emph{Fixed delay plus mean wait, three cars (post hoc)}}\\
yes & delay+wait & pool & 18.09 & +4.09 & +0.08$^\circ$ & +0.05$^\circ$ & 20.09 & +6.00 & +1.26 & +4.36\\
yes & delay+wait & outside & 18.09 & +1.90 & $-$0.17 & $-$0.02$^\circ$ & 20.09 & $-$3.81 & $-$4.38 & $-$4.96\\
\bottomrule
\end{tabular}
\end{table*}

\paragraph{Pickup travel}
With four cars and a shared queue, removing pickup travel and ignoring location in dispatch decisions nearly eliminated lateness under human transport. It fell from 3.04\% under the reference roster and 7.07\% under the lean roster to 0.01\% under both.

This simplification changed which rule performed worst when transporters handled the handoffs. With pickup travel, RI produced the largest increase in lateness. Without it, PX did. Under the lean roster, the paired difference between RI and PX fell from 4.03 percentage points (95\% interval 3.85 to 4.21) to $-0.07$ points (interval $-0.09$ to $-0.04$).

When other staff helped immediately under the lean roster, the same simplification turned reductions of 0.39 to 0.79 points into increases of 0.01 to 0.11 points. The baseline left little room for improvement. For every recorded route and task class, handling the item and carrying it to its destination took less time than the deadline allowed. Without pickup travel, only queues or congestion could delay a transporter enough to miss a deadline. On average, just 0.7 requests per run were late under human transport. Adding robots meant about 1 to 12 more late or incomplete requests out of roughly 10,900 per run.

The effect on mean completion time also changed. Under RI and PX, reductions became increases of 0.35 and 0.31 minutes, respectively. ARAD still shortened the mean by 0.035 minutes.

\paragraph{Handoff arrangement}
The effect of handoffs depended on whether the model included pickup travel. With four cars, a shared queue, and the lean roster, all three rules increased lateness when transporters loaded and unloaded the robots. The increases ranged from 1.41 to 5.44 points. When other staff could help immediately, all three rules reduced lateness by 0.39 to 0.79 points. For RI, the difference between the two arrangements was 5.82 points (95\% paired interval 5.61 to 6.04). Without pickup travel, changing the handoff arrangement shifted each estimate by at most 0.09 points under the lean roster, regardless of how we modeled elevators.

\paragraph{Elevator queue}
Replacing the queue for four cars with a fixed delay changed which rule performed best. Consider the lean roster with pickup travel and immediate help from other staff. In the queue model, PX reduced lateness the most. ARAD performed best with a fixed delay. The paired difference in lateness between ARAD and PX shifted from 0.20 points (95\% interval 0.12 to 0.29) to $-0.05$ points (interval $-0.10$ to $-0.01$).

The fixed delay also lowered baseline lateness under human transport from 3.04\% to 1.21\% with the reference roster and from 7.07\% to 4.09\% with the lean roster. Under the lean roster, both models still agreed on when robots helped. All three rules increased lateness with transporter handoffs and reduced it with immediate help from other staff.

\paragraph{Reducing elevator capacity}
With three cars instead of four, two rules lost their benefit even when other staff could help immediately. Under the lean roster, RI now increased lateness by 0.45 points and ARAD by 0.38 points. The paired change in the RI effect was 0.83 points (95\% interval 0.58 to 1.08). For ARAD it was 0.96 points (interval 0.69 to 1.23). PX still reduced lateness by 0.47 points.

The waiting times help explain how robots could speed up deliveries on average while more urgent requests missed their deadlines. Across the three rules, work on a request began 1.9 to 2.6 minutes sooner on average. Yet the mean wait for an elevator rose by 0.4 to 0.5 minutes per trip from a baseline of 2.5 minutes. Mean completion time fell by 1.1 to 1.9 minutes, and lateness among nonurgent requests fell by 1.0 to 2.5 points. Among urgent requests, however, lateness rose by 2.4 to 3.3 points.

Under the reference roster with three cars and immediate help, RI shortened both waits. Its effect on lateness changed in the opposite direction, from an increase of 0.07 points with four cars to a reduction of 1.08 points with three.

\paragraph{Adding the average wait}
A fixed delay alone cannot reflect a change in capacity. Even after we added the mean wait for the corresponding number of cars, the model missed the reversals. With three cars, the lean roster, and immediate help, it predicted reductions of 3.81 to 4.96 points under all three rules. Under the reference roster, it predicted that RI would increase lateness by 1.90 points. The queue model predicted a reduction of 1.08 points.

With four cars and the lean roster, adding the mean wait gave the same direction of change as the queue model. Yet with immediate help, the model still favored ARAD over PX by 0.12 points (ARAD minus PX, $-0.12$ points, 95\% interval $-0.19$ to $-0.05$).

\paragraph{Outcome measure}
With pickup travel, the lean roster, and a queue for four cars, mean completion time followed the same pattern as overall lateness. Across the three rules, it rose by 0.85 to 3.09 minutes when transporters handled the handoffs and fell by 0.47 to 0.91 minutes when other staff could help immediately. With immediate help, only PX showed a reduction in urgent lateness for which the exploratory 95\% interval excluded zero.

Without pickup travel, the ranking depended on the outcome. When transporters handled the handoffs, RI increased mean completion time the most, while PX caused the largest increase in lateness.

\subsection{Elevator bank and recorded elevator groups}
\label{sec:elevator}

Lateness rose sharply when the number of effective cars fell from four to three (Table~\ref{tab:elevator}). With a cycle time of 2.2 minutes, lateness under human transport rose from 2.9\% to 20.4\% under the reference roster and from 6.9\% to 33.7\% under the lean roster.

Daily averages concealed the busiest hours. Under the reference roster, daily utilization rose from 27\% to 38\%, yet the share of arrivals during overloaded hours rose from 4.6\% to 30.5\%. We classify an hour as overloaded when offered load reaches at least 95\% of capacity. With four cars, RI raised the share of arrivals during these hours from 4.6\% to 5.8\% under the reference roster and from 8.1\% to 10.8\% under the lean roster. The grid was too coarse to locate the transition more precisely or detect a small shift due to robots.

Adding 24 passenger trips per hour in the scenario with four cars increased lateness under human transport to 12.7\%. The increase attributable to RI grew from 3.3 to 5.5 points.

\begin{table*}[!t]
\centering\scriptsize
\caption{Human transport over the elevator grid (20 seeds). Overloaded hours: hours of a simulated day with offered load of at least 0.95 of capacity.}
\label{tab:elevator}
\begin{tabular}{lrrrrr}
\toprule
Elevator cars & 2 & 3 & 4 & 6 & 8 \\
\midrule
\multicolumn{6}{l}{\textit{Reference roster}, cycle 1.2 min}\\
\quad Late or incomplete, \% & 13.6 & 1.0 & 0.6 & 0.5 & 0.5\\
\quad Arrivals in overloaded hours, \% & 25.4 & 1.2 & 0.0 & 0.0 & 0.0\\
\quad Daily utilization, \% & 36 & 23 & 18 & 12 & 9\\
\quad Mean wait, min & 4.83 & 0.47 & 0.12 & 0.01 & 0.00\\
\multicolumn{6}{l}{\textit{Reference roster}, cycle 2.2 min}\\
\quad Late or incomplete, \% & 65.9 & 20.4 & 2.9 & 1.3 & 1.2\\
\quad Arrivals in overloaded hours, \% & 55.4 & 30.5 & 4.6 & 0.1 & 0.0\\
\quad Daily utilization, \% & 62 & 38 & 27 & 18 & 14\\
\quad Mean wait, min & 23.70 & 6.13 & 0.89 & 0.10 & 0.02\\
\multicolumn{6}{l}{\textit{Reference roster}, cycle 4.0 min}\\
\quad Late or incomplete, \% & 98.4 & 71.2 & 54.5 & 9.2 & 5.3\\
\quad Arrivals in overloaded hours, \% & 63.4 & 55.5 & 52.4 & 9.7 & 1.1\\
\quad Daily utilization, \% & 99 & 68 & 50 & 30 & 22\\
\quad Mean wait, min & 55.70 & 24.42 & 15.39 & 1.36 & 0.24\\
\multicolumn{6}{l}{\textit{Lean roster}, cycle 2.2 min}\\
\quad Late or incomplete, \% & 72.4 & 33.7 & 6.9 & 4.2 & 4.1\\
\quad Arrivals in overloaded hours, \% & 50.8 & 44.3 & 8.1 & 0.0 & 0.0\\
\quad Daily utilization, \% & 67 & 44 & 32 & 21 & 16\\
\quad Mean wait, min & 7.33 & 2.46 & 0.52 & 0.04 & 0.00\\
\bottomrule
\end{tabular}
\end{table*}

Travel to the pickup point accounted for much of the demand on elevators. In the comparison with two cars, lateness under human transport fell from 65.9\% to 2.9\% when we omitted pickup travel and ignored location in assignments. Where transporters waited between deliveries also mattered. Requiring them to return to the dispatch point after each delivery increased baseline lateness by 1.5 to 3.9 points across the three scenarios we examined. It also increased the RI penalty by 1.1 to 2.8 points.

Five virtual layouts scaled route distances by 0.7 to 1.6 and kept, removed, or added elevator rides. At the reference roster, human lateness ranged from 0.45\% without elevator rides to 72.8\% with one extra ride and longer vertical travel per route. The RI penalty stayed between 1.9 and 3.6 points.

When we modeled the 34 recorded elevator groups separately, the results came closest to those for the pooled bank at assumed background occupancy levels of 30\% to 50\% (Table~\ref{tab:groups}). Over that range, RI raised lateness by 2.88 to 4.87 points, depending on staffing and occupancy.

In the scenario with three cars, the order in which robots and people boarded mattered more than the extra time a robot occupied a car. Extending each robot ride by up to one minute increased lateness by at most 2.1 points. Giving robots priority raised the RI penalty from 5.9 to 7.5 points. Giving people priority reduced it to 1.4 points.

\begin{table*}[!t]
\centering\scriptsize
\caption{Recorded elevator groups instead of the pooled bank (20 seeds). Background: share of car time taken by unobserved use. H: late requests under human transport, \%; ARAD, RI: difference against H, pp; Wait: mean elevator wait under H, min. First row: pooled bank.}
\label{tab:groups}
\setlength{\tabcolsep}{4pt}\begin{tabular}{lrrrrrrrr}
\toprule
 & \multicolumn{4}{c}{Reference roster} & \multicolumn{4}{c}{Lean roster} \\
\cmidrule(lr){2-5}\cmidrule(lr){6-9}
Elevators & H & ARAD & RI & Wait & H & ARAD & RI & Wait \\
\midrule
Pooled bank, 4 cars & 2.9 & +0.05 & +3.26 & 0.89 & 6.9 & +3.58 & +5.47 & 0.52\\
Groups, background 0\% & 1.3 & +0.02 & +2.94 & 0.10 & 4.3 & +1.88 & +4.17 & 0.07\\
Groups, background 30\% & 1.9 & +0.04 & +2.88 & 0.44 & 6.2 & +2.19 & +4.41 & 0.42\\
Groups, background 40\% & 2.3 & +0.05 & +3.01 & 0.66 & 7.8 & +2.46 & +4.41 & 0.66\\
Groups, background 50\% & 3.3 & +0.04 & +3.02 & 1.02 & 10.9 & +2.99 & +4.87 & 1.04\\
Groups, background 60\% & 5.0 & $-$0.01 & +3.27 & 1.59 & 17.8 & +4.08 & +5.55 & 1.67\\
Groups, background 70\% & 8.9 & +0.07 & +3.51 & 2.71 & 34.8 & +4.91 & +5.62 & 2.94\\
Groups, background 80\% & 18.9 & +0.12 & +3.98 & 5.63 & 60.5 & +4.26 & +4.02 & 5.76\\
\bottomrule
\end{tabular}
\end{table*}

\subsection{Why robot missions are late}
\label{sec:decomposition}
\begin{figure*}[!t]
\centering
\includegraphics[width=0.8\linewidth]{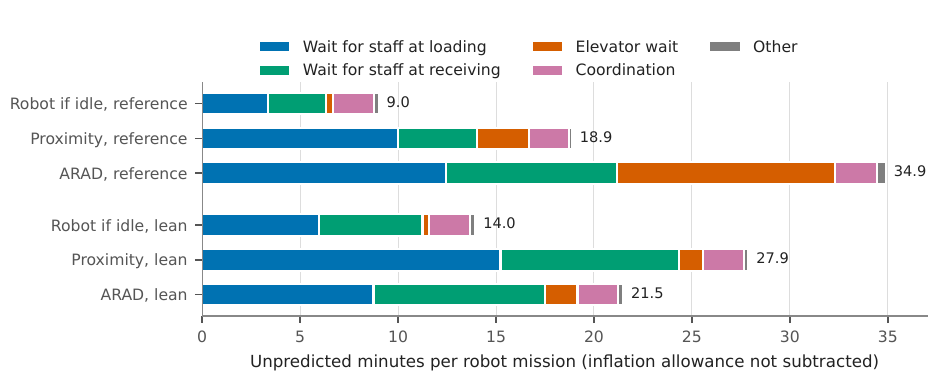}
\caption{Components of mission time omitted from the base prediction. Other time includes waiting for a robot, forced charging, recovery from failures, and deviations from predicted travel time.}
\label{fig:decomposition}
\end{figure*}

Robots often waited for staff to load them or receive an item. We examined 94,318 missions to see how much time these waits added (Table~\ref{tab:decomposition} and Fig.~\ref{fig:decomposition}). Under RI with the reference roster, missions took 28.4 minutes on average. The dispatcher predicted 20.3 minutes, and robots spent 6.3 minutes waiting for staff. With the lean roster, the prediction barely changed (20.4 minutes), but the wait for staff rose to 11.3 minutes and the mean mission time reached 33.4 minutes.

Across the six scenarios in Fig.~\ref{fig:decomposition}, waiting for staff accounted for 61\% to 87\% of the time components omitted from the base prediction. Across the four scenarios for ARAD and PX in Table~\ref{tab:decomposition}, 52\% to 95\% of robot missions finished late.
\begin{table*}[!t]
\centering\scriptsize
\caption{Robot missions: share late, predicted (Pred.) and realized (Real.) time from admission to completion, and mean unpredicted components (min): waiting for staff, elevator waiting (Elev.) and coordination (Coord.).}
\label{tab:decomposition}
\setlength{\tabcolsep}{3.5pt}\begin{tabular}{lrrrrrrrr}
\toprule
 & & & & & \multicolumn{2}{c}{Wait for staff} & & \\
\cmidrule(lr){6-7}
Rule & Missions & Late, \% & Pred. & Real. & Loading & Receiving & Elev. & Coord. \\
\midrule
\multicolumn{9}{l}{\textit{Reference roster}}\\
\quad Robot if idle & 42\,059 & 23.5 & 20.3 & 28.4 & 3.4 & 2.9 & 0.4 & 2.1\\
\quad Proximity & 826 & 51.7 & 16.2 & 32.5 & 10.0 & 4.1 & 2.6 & 2.0\\
\quad ARAD & 215 & 94.9 & 18.7 & 47.3 & 12.5 & 8.7 & 11.1 & 2.1\\
\multicolumn{9}{l}{\textit{Lean roster}}\\
\quad Robot if idle & 38\,132 & 36.2 & 20.4 & 33.4 & 6.0 & 5.3 & 0.3 & 2.1\\
\quad Proximity & 5\,432 & 66.7 & 20.8 & 46.1 & 15.2 & 9.1 & 1.2 & 2.1\\
\quad ARAD & 7\,654 & 88.6 & 18.3 & 37.1 & 8.7 & 8.8 & 1.6 & 2.1\\
\bottomrule
\end{tabular}
\end{table*}

Figure~\ref{fig:effects} shows what happened when other staff could help immediately. Under the reference roster, the RI penalty fell from 3.08 to 0.07 points. Under the lean roster, all five rules changed direction. With transporter handoffs, lateness rose by 1.41 to 5.44 points relative to human transport. With immediate help from other staff, it fell by 0.28 to 0.79 points. Even the largest reduction was about half the reduction achieved by adding two transporters per shift.

\subsection{Global sensitivity}
\label{sec:sensitivity}

\begin{figure*}[!t]
\centering
\includegraphics[width=0.8\linewidth]{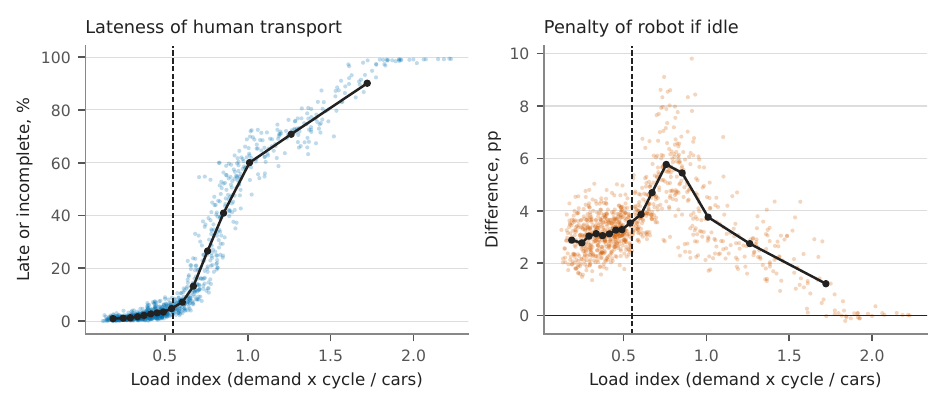}
\caption{Lateness of human transport (left) and effect of Robot if idle (right) against the load index $\Lambda$ of Eq.~\eqref{eq:load}. Points show the 1,024 evaluations in matrices $A$ and $B$. The line shows means for 16 bins over all 5,632 evaluations, and the dashed line marks the reference settings.}
\label{fig:sobol}
\end{figure*}

Together, elevator capacity, cycle time, and demand explained 97\% of the variation in lateness under human transport across the input ranges we examined (Table~\ref{tab:sobol} and Fig.~\ref{fig:sobol}). Their individual contributions summed to 82\%.

\begin{table*}[!t]
\centering\scriptsize
\caption{First-order ($S$) and total ($S_T$) Sobol indices of the variance-based design, ordered by $S_T$ of the penalty. Last two rows: share of variance explained by the three elevator inputs together and by the load index of Eq.~\eqref{eq:load}.}
\label{tab:sobol}
\setlength{\tabcolsep}{4pt}\begin{tabular}{l*{4}{>{\raggedleft\arraybackslash}p{0.12\linewidth}}}
\toprule
 & \multicolumn{2}{c}{Lateness of human transport} & \multicolumn{2}{c}{Penalty of robot if idle} \\
\cmidrule(lr){2-3}\cmidrule(lr){4-5}
Input & $S$ & $S_T$ & $S$ & $S_T$ \\
\midrule
Elevator cars & 0.64 & 0.80 & 0.09 & 0.87 \\
Elevator cycle & 0.13 & 0.26 & 0.03 & 0.74 \\
Demand & 0.06 & 0.14 & 0.08 & 0.61 \\
Coordination time & 0.00 & 0.00 & 0.04 & 0.10 \\
Walking speed & 0.00 & 0.00 & 0.00 & 0.10 \\
Congestion spread & 0.00 & 0.00 & 0.00 & 0.09 \\
Handling time & 0.00 & 0.00 & 0.00 & 0.09 \\
Robot speed & 0.00 & 0.00 & 0.01 & 0.08 \\
Robot reliability & 0.00 & 0.00 & 0.00 & 0.06 \\
\addlinespace
Cars, cycle, and demand jointly & 0.97 & -- & 0.70 & -- \\
Load index $\Lambda$ & 0.96 & -- & 0.56 & -- \\
\bottomrule
\end{tabular}
\end{table*}

Interactions mattered more for the effect of RI. The individual contributions of the same three inputs summed to 19\% of the variance (95\% interval 14\% to 24\%). Together, the inputs explained 70\% (interval 67\% to 73\%). These estimates apply to the reference roster with transporter handoffs over the selected input ranges. Separately, we used the two replications at each Latin hypercube point to estimate how much variation came from simulation noise. It accounted for about 18\% of the variance of a single paired RI difference in that design.

The load index $\Lambda$ alone explained 56\% of the variance in the RI effect (interval 52\% to 60\%). The mean increase in lateness was 2.9 points for $\Lambda\le0.3$ and 5.7 points for values from 0.7 to 0.8. Above 1.5, it fell to about 0.9 points because nearly all requests were already late. In the Latin hypercube design, lateness was higher under RI than under human transport in 99.2\% of paired comparisons.

\subsection{Robustness to the roster and to the elevator allowance}

\label{sec:robustness}

\begin{figure*}[!t]
\centering
\includegraphics[width=0.8\linewidth]{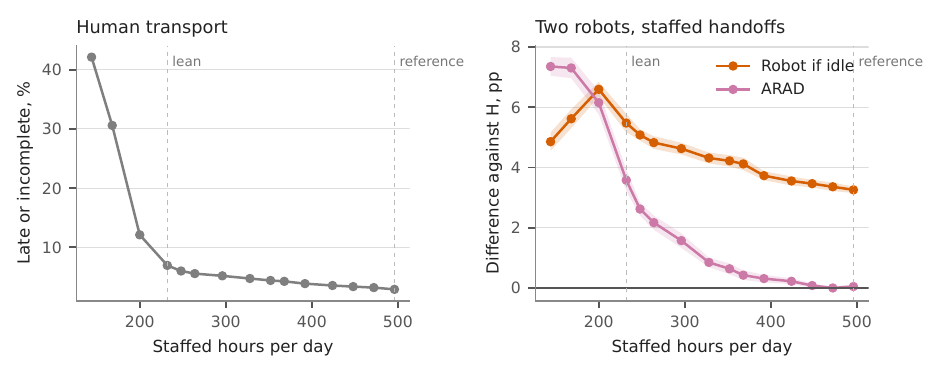}
\caption{Lateness under human transport (left) and the change in lateness under two robot rules (right) across 15 staffing levels. Bands show 95\% intervals based on 20 seeds. Dashed lines mark the lean and reference rosters.}
\label{fig:roster}
\end{figure*}

Across the 15 scaled rosters, RI increased lateness by up to 6.6 points (Fig.~\ref{fig:roster}). ARAD increased it by up to 7.4 points at the smallest rosters and had little effect at 448 or more staffed hours per day. ARAD requires all transporters to be occupied before admitting any request, and applies additional gates to requests of lower priority (Section~\ref{sec:rules}). Increasing $\alpha$ in Eq.~\eqref{eq:prediction} from 0 to 0.6 reduced the RI penalty from 3.3 to 2.6 points at the reference roster and from 5.6 to 4.5 at the lean roster. The ARAD penalty at the lean roster fell from 3.9 to 2.5 points.

\section{Discussion}
\label{sec:discussion}
\subsection{Implications for modeling practice}
A hospital deciding whether to add robots may need a different level of detail from one choosing among dispatch rules. With four elevator cars and the lean roster, a fixed delay and an explicit queue agreed on whether robots reduced lateness. Yet they favored different rules when other staff could help immediately. With three cars, even adding the average wait to the fixed delay failed to reproduce the change in direction for RI and ARAD.

Replacing the queue changes two things at once. It removes variation in waiting times, and it deprives RI and ARAD of the information about occupied cars and queued rides that they use when assigning requests. Our comparison captures both changes. To judge when an explicit queue matters, modelers can examine how many trips require an elevator each hour and how long each trip occupies a car.

A robot can take over a trip without freeing a transporter for the entire delivery. A deployment model should specify who loads and unloads the robot, how long these tasks take, and what other duties might keep staff from helping. It should also account for the trip to the pickup point. Where people and robots start affects which requests they can serve and how often they need elevators.

Two comparisons make the results easier to interpret. Adding transporters provides a staffing benchmark for the gains attributed to robots. Reporting urgent lateness alongside overall lateness and mean completion time shows whether faster service on average comes at the expense of urgent deliveries.

\subsection{Limitations}
The Freiburg data describe when requests arrived and which routes connected their origins and destinations. We had to make assumptions about staffing, service times, deadlines, and the elevator capacity available for deliveries. Published values from other hospitals help assess whether some estimates are plausible. Validating the model for Freiburg would require local observations of completion times, passenger demand, and staff handoffs.

The pooled elevator model omits the movement and control of individual cars. Two further assumptions favor robots. We assume that staff outside the transporter pool can help immediately whenever we assign them to handoffs. We also set the reference robot speed to 54~m/min. In one hospital pilot, hallway obstacles limited a courier robot to an average of about 15~m/min \cite{kirschling2009}, below the range we examined. Our results show how model assumptions affect comparisons within the simulated scenarios. They cannot establish how a fleet would perform in Freiburg.

\section{Conclusions}
\label{sec:conclusions}
Whether robots helped staff meet deadlines depended on how the simulation represented the work that people and robots shared. The exploratory experiment also showed that two models could agree on whether robots helped and still favor different dispatch rules.

\emph{RQ1.} Omitting pickup travel and ignoring location in dispatch decisions nearly eliminated lateness under human transport. When transporters handled the handoffs, PX replaced RI as the worst performing rule. With immediate help from other staff, small increases in lateness replaced the gains.

When the model included pickup travel, all three rules raised lateness under the lean roster with four cars if transporters handled the handoffs. All three reduced it when other staff could help immediately. In that case, the queue model favored PX and the fixed delay favored ARAD. With three cars, RI and ARAD increased lateness in the queue model. Even after we added the average wait, the fixed delay model still predicted that both rules would reduce lateness.

\emph{RQ2.} At the reference cycle time and demand, reducing capacity from four effective cars to three raised the load index from 0.55 to 0.73. Lateness under human transport rose sharply even though daily utilization remained moderate. With four cars, RI raised the share of elevator arrivals during overloaded hours by 1 to 3 percentage points. The grid was too coarse to determine whether robots shifted the transition.

\emph{RQ3.} Adding two transporters per shift reduced lateness by 0.28 percentage points under the reference roster and 1.46 points under the lean roster. Robots often had to wait for the same transporters they were meant to relieve. Even with immediate help from other staff, the largest reduction under the lean roster was about half the gain from adding two transporters.

\emph{RQ4.} Elevator capacity, cycle time, and demand together explained 97\% of the variance in lateness under human transport. For the effect of RI, they explained 70\% together, although their individual contributions summed to just 19\%. A single load index captured 56\% of the variance in the RI effect.

Before using the model to plan a deployment, we would measure how long robots wait for elevators and staff, then test handoff arrangements that account for the other duties of local staff.

\section*{CRediT authorship contribution statement}
\textbf{Krzysztof Siwek:} Conceptualization, Methodology, Software, Formal analysis, Investigation, Writing -- original draft, Writing -- review and editing. \textbf{Aleksandra \'Swietlicka:} Conceptualization, Methodology, Software, Formal analysis, Investigation, Writing -- original draft, Writing -- review and editing. Both authors contributed equally to this work.

\section*{Declaration of competing interest}
The authors declare that they have no known competing financial interests or personal relationships that could have appeared to influence the work reported in this paper.

\section*{Funding}
This research did not receive any specific grant from funding agencies in the public, commercial, or not-for-profit sectors.

\section*{Data availability}
The simulator, configurations, and analysis scripts are available in the \href{https://github.com/siwekk/hospital-sim-transport-robot}{GitHub repository}. Version 1.3 of the replication archive is available on Zenodo under DOI \href{https://doi.org/10.5281/zenodo.25410007}{10.5281/zenodo.25410007}~\cite{siwek2026replication}. It contains the raw outputs for all 24,773 runs reported here, including the 840 runs that add the mean wait to the fixed elevator delay. It also contains experimental designs and manifests that record the hashes of the simulator and its inputs, as well as the scripts for the experiment with the added mean wait. The original transport requests and pathway network are available from the source dataset \cite{hess2026}.

\section*{Declaration of generative AI and AI-assisted technologies in the manuscript preparation process}
During manuscript preparation, the authors used Claude Code with Opus 5.5 (Anthropic) and OpenAI GPT-6.2 Sol for language editing and code refactoring. The authors are responsible for the final text, analyses, and interpretation.

\IEEEtriggeratref{52}
\bibliographystyle{IEEEtran}
\bibliography{references}

\end{document}